# Development and internal validation of an XGBoost model for predicting depressive symptom severity using wearable data in RADAR-MDD

Niamh Errington[1], Faith Matcham[2], Sara Siddi[3,4], Femke Lamers[5], Carolin Oetzmann[1], Daniel Leightley[6], Yuezhou Zhang[1], Amos A. Folarin[1,7], Josep Maria Haro[3,4], Brenda W.J.H. Penninx[5], Til Wykes[1,7], Richard J.B. Dobson[1,8,9], Vaibhav A. Narayan[10], Matthew Hotopf[1,7], Srinivasan Vairavan[1,11‡],Nicholas Cummins[1,9‡], Ewan Carr[1‡], and The RADAR-CNS Consortium[12]

[‡]Contributed equally as senior authors.

1. Institute of Psychiatry, Psychology and Neuroscience, King’s College London, London, UK

2. School of Psychology, University of Sussex, Falmer, UK

3. Impact and Prevention of Mental Disorders Research Group, Sant Joan de Déu Research Institut, Esplugues de Llobregat, Spain.

4. Mental Health Networking Biomedical Research Centre (CIBERSAM), Madrid, Spain

5. Department of Psychiatry, Amsterdam University Medical Centre, Vrije Universiteit, Amsterdam Public Health Research Institute and Amsterdam Neuroscience, Amsterdam, NL

6. School of Life Course & Population Sciences, King’s College London, London, England

7. South London and Maudsley NHS Foundation Trust, London, UK

8. Institute of Health Informatics, University College London, London, UK

9. NIHR Biomedical Research Centre: Maudsley

10. Davos Alzheimer's Collaborative, Geneva, Switzerland

11. Johnson and Johnson, Titusville, NJ, USA

12. www.radar-cns.org

# Keywords

# Abstract

**Background**: Remote measurement technologies (RMT), including wearable devices and smartphones, may support passive monitoring of mental health and earlier intervention, aligning with the National Health Service (NHS) 10 Year Health Plan’s emphasis on preventative, digitally-enabled care. However, the extent to which passively collected data can predict depressive symptom severity remains uncertain.

**Objective**: To determine whether wearable-derived features improve subsequent prediction of depressive symptom severity beyond baseline characteristics and recent self-reported symptoms in individuals with recurrent Major Depressive Disorder (MDD) participating in the large clinical cohort.

**Methods**: We developed and internally validated prediction models for fortnightly depressive symptom severity, measured using the 8-item Patient Health Questionnaire (PHQ-8). Candidate predictors included Fitbit-derived features summarising physical activity, heart rate, steps, and sleep over 14-day windows, together with baseline demographic characteristics, baseline clinical questionnaire measures, and the latest available PHQ-8 score. Models for different feature configurations were developed using gradient-boosted decision trees (XGBoost) and evaluated using nested cross-validation grouped by participant. Performance was assessed in terms of calibration, RMSE, and $R^2$.

**Results**: The analytical sample included 465 participants contributing 7,362 fortnightly assessment windows. Models that included the latest available PHQ-8 score consistently showed better predictive performance and calibration than models using wearable-derived features alone (e.g., using all passive Fitbit features, RMSE = 7.60, $R^2$ = 0.089 without recent PHQ-8; RMSE = 4.69 and $R^2$ = 0.48 with recent PHQ-8). Models using passive Fitbit features alone showed poor calibration on flexible calibration curves (intercept = 7.03; slope = 0.28), whereas curves indicated closer agreement between predicted and observed PHQ-8 scores in models including recent PHQ-8 (intercept = 2.59 ; slope = 0.73).

**Conclusions**: In our cohort, wearable-derived features had limited predictive value for fortnightly PHQ-8 symptom severity when used in isolation. Recent self-reported depressive symptom severity was the strongest predictor of subsequent PHQ-8 scores, and passive wearable features added little predictive value beyond this information. These findings suggest that passive wearable data may be more useful as complementary contextual information than as standalone predictors of short-term depressive symptom severity. These findings also highlight the inherent lack of strong association between subjective symptoms and objective features of depression and the inherent heterogeneity necessitating personalized approaches in modelling passive wearable data. Further work is needed to evaluate whether RMT-derived features offer greater predictive value over longer time horizons, for clinically significant deterioration or relapse. More personalised modelling strategies, including representation learning approaches such as autoencoders and foundation models, may better capture individual behavioural trajectories and latent temporal structure in wearable data.

# Introduction

Major depressive disorder (MDD) is common, recurrent, and clinically heterogeneous, with substantial variation in symptom course over time [1, 2]. Major depressive disorder (MDD) is common, recurrent, and clinically heterogeneous, with substantial variation in symptom course over time and periods of increased relapse risk. In routine care, however, monitoring is still largely based on intermittent clinical review and self-reported symptom questionnaires. These measures remain essential, but they provide only snapshots of a fluctuating condition. Longitudinal monitoring is, therefore, important for identifying symptom worsening.

Remote measurement technologies (RMTs), including smartphones and wearable devices, offer a way to supplement conventional symptom monitoring. Passively collected data on physical activity, sleep, and heart rate may capture behavioural and physiological changes associated with depressive symptoms [3]. In principle, these data could support earlier identification of deterioration or relapse, reduce reliance on clinic-based assessment, and provide a more continuous picture of symptom trajectories. However, RMT-derived features are indirect proxies rather than direct measures of mood [4], and it remains unclear whether they can provide sufficiently accurate prediction to serve either as a scalable alternative to frequent symptom questionnaires or as a useful complement to existing clinical information.

The existing literature suggests promise, but remains methodologically uneven. Reviews of passive sensing and machine-learning approaches in mental health have identified associations between depression and features derived from movement, sleep, heart rate and smartphone behaviour. Some have reported promising performance, particularly when models combine multiple data streams or use personalised modelling strategies [5, 6]. However, recent reviews highlight recurring limitations, including small samples, short monitoring periods, heterogeneous feature engineering, limited validation, inconsistent reporting, and evaluation strategies that may not fully account for repeated observations from the same participant. A 2025 scoping review of passive sensing and machine learning in clinically diagnosed mental disorders found that most studies were small, with a median sample size of 61 participants, and that external validation was rare [7]. A systematic review focused on longitudinal depression monitoring identified only nine eligible studies using smartphone or wearable data in diagnosed depression, and emphasised the need for longer studies, stronger reporting, and clinically interpretable evaluation [8]. For clinical use, it is also important to determine whether passive data add meaningful information beyond recent symptom ratings, which are often highly predictive of near-term symptom severity.

Several studies have attempted to predict depressive symptoms or mood states using combinations of smartphone and wearable data, including GPS-derived mobility, sleep duration, step count, heart rate, phone use and call logs [9-11]. Some have reported promising predictive performance, particularly when models combined multiple data streams or incorporated personalised modelling strategies. However, many studies have been limited by small cohorts, short follow-up, non-clinical or mixed samples, and evaluation strategies that may not fully address the dependence between repeated observations from the same participant.

The Remote Assessment of Disease and Relapse (RADAR)-MDD study provides an opportunity to examine these questions in a large longitudinal cohort of people with recurrent MDD [12, 13]. The study recruited 623 participants across three European sites and followed them for up to 24 months, collecting repeated symptom assessments, such as the 8-item Patient Health Questionnaire (PHQ-8)[14], alongside passive data from wearable devices and smartphones. Other work using RADAR-MDD has shown that wearable-derived sleep features, including sleep variability and fragmentation, are associated with relapse and depression severity[12, 15, 16]. However, it remains unclear whether multiple wearable-derived data streams can be combined into validated prediction models, and whether they improve prediction of depressive symptom severity beyond baseline clinical information and previous PHQ-8 scores.

In this study, we developed and internally validated machine-learning models to predict depressive symptom severity, measured using the PHQ-8, in participants with recurrent MDD from the RADAR-MDD cohort. We used Fitbit-derived activity, heart rate, step count, and sleep features aggregated over 14-day windows, and compared models using different combinations of RMT-derived features, baseline demographic and clinical variables, and recent PHQ-8 scores. We used grouped nested cross-validation to reduce optimism and leakage from repeated observations, with model tuning performed separately from outer-fold evaluation. Our primary objective was to quantify the predictive performance of combined wearable-derived data streams and to assess whether they improved prediction beyond baseline information and recent self-reported depressive symptom severity.

# Methods

## Data

Data were drawn from the Remote Assessment of Disease and Relapse in MDD (RADAR-MDD) study, a multi-centre prospective observational cohort study designed to evaluate whether multiparametric RMT data could be used to monitor illness progression and predict relapse in people with MDD. A detailed description of the RADAR-MDD protocol and inclusion criteria is available elsewhere [12]. Briefly, the study recruited 623 participants with a recent history of recurrent MDD, defined as an episode within the previous two years, and to follow them for up to 24 months. Participants were recruited across three sites: King’s College London (KCL), UK; Amsterdam University Medical Centre (VUmc), the Netherlands; and Centro de Investigación Biomédica en Red (CIBER), Barcelona, Spain. Participants were recruited into the RADAR-MDD study between November 2017 and June 2020. The final follow up date was April 2021[13].

RADAR-MDD collected both passive and active RMT data. Passive data were collected through participants’ smartphones and Fitbit devices and included measures that did not require direct participant input, such as GPS-derived mobility, heart rate, step count, sleep, and active minutes. Active data were collected through app-delivered questionnaires completed by participants. Data collection and management were supported by RADAR-base, an open-source mobile health platform developed for remote monitoring studies [17].

### Ethics

Ethical approval for the collection of RADAR-MDD data in London was granted by the Camberwell St Giles Research Ethics Committee (17/LO/1154), *Fundacio Sant Joan de Deu* Clinical Research Ethics Committee (CI: PIC-128-17) in Barcelona, and by the *Medische Ethische Toetsingscommissie VUmc* (2018.012–NL63557.029.17) in Amsterdam. All participants provided written informed consent.

### Patient Involvement

The RADAR-MDD protocol was co-developed with a patient advisory board who shared their views on several user-facing aspects of the study, including the choice and frequency of survey measures, the usability of the study app, participant-facing documents, selection of optimal participation incentives, selection, and deployment of wearable devices, as well as analysis plans [18].

## Measures

### Outcomes

Depressive symptoms were assessed fortnightly using the PHQ-8, a questionnaire consisting of eight questions relating to depressive symptoms, with each question scored 0-3, for a total score between 0 and 24. The PHQ-8 is a modified version of the PHQ-9, removing the final question about suicidal thoughts [19]. Participants were instructed to complete the PHQ-8 every 14 days. Where multiple PHQ-8 responses were recorded on the same day ($n = 182$), the first completed questionnaire was retained; incomplete responses were replaced by the next available completed questionnaire from that day.

### Prediction windows

To preserve the intended assessment schedule while allowing for modest variation in completion timing, questionnaires occurring within a ±3-day interval around the target 14-day period (i.e., 11–17 days after the previous assessment) were retained, while those outside this range were excluded. RMT windows were aligned with the PHQ-8 reference period. Participants with fewer than two completed PHQ-8 assessments were removed to ensure sufficient longitudinal data for modelling. Aggregation windows of 3, 7, 14, and 28 days were initially explored as part of preliminary analyses. Shorter windows (3 and 7 days) contained insufficient RMT data for reliable feature derivation, whereas the 28-day window resulted in substantial reductions in available PHQ-8 observations following removal of interim questionnaires. Consequently, a 14-day aggregation window was selected. This window covered the same time period as the PHQ-8. Within each window, several approaches to feature aggregation were considered.

### Candidate features

We considered 113 features measured across four data streams: physical activity, heart rate, steps, and sleep. We then considered the combined streams. For sleep, this included 13 features, such as time in bed and REM percentage. For the heart rate stream, 20 features were utilised, for example, mean heart rate during sedentary periods. For physical activity, 9 features were considered, such as number of sedentary minutes, averaged by hour across the day. Fourteen features were studied from the steps stream, including mean of steps per minute along all day. Twelve baseline demographic variables were included in every model, for example age at enrolment and BMI. Forty-five additional questionnaire variables were added to some models. See Supplementary Table 1 for a full list of candidate features.

Prior to modelling, all features underwent preprocessing and quality control (Supplementary Methods). Briefly, duplicate records, out-of-scope variables, and participant days with substantial missingness (>50% of RMT data within a 14-day window) were removed. Continuous variables were winsorised to reduce the influence of extreme values (Supplementary Table 1). At the variable level, features with >50% missingness across the dataset were excluded. No data were imputed, and missing data was passed to the XGBoost models. The hyperparameters for models were recorded (Supplementary Table 2).

To assess the impact of preprocessing on symptom distributions, chi-square tests of homogeneity were conducted to compare PHQ-8 response distributions before and after data cleaning, with adjustment for multiple testing using the Benjamini–Hochberg procedure.

### Feature engineering

Feature engineering was used to summarise the passive RMT data within each 14-day window aligned to PHQ-8 assessments. For each wearable-derived data stream, we considered five aggregation levels: 1) median; 2) median plus variance; 3) linear slope; 4) linear slope plus variance; and 5) autocorrelation. These levels were intended to capture different aspects of the data: the median summarised typical behaviour during the window, variance captured within-window variability, linear slope represented directional change over time, and autocorrelation captured temporal dependence in repeated measurements. Two of these levels; median plus variance, and linear slope plus variance, combined information on central tendency or trend with variability within the same 14-day window.

## Model development and internal validation

We developed and internally validated a series of prediction models for depressive symptom severity, measured using the PHQ-8. We first compared five Fitbit-derived data configurations: physical activity, heart rate, steps, sleep, and all passive Fitbit data combined. For each configuration, we considered five aggregation methods over 14-day windows. For each Fitbit data configuration and aggregation method, we then evaluated four models to assess the contribution of different feature types:

1. Baseline demographics only;
2. Baseline demographics plus most recent PHQ-8 score;
3. Baseline demographics plus baseline questionnaires; and
4. Baseline demographics plus baseline questionnaires plus most recent PHQ-8 score.

This resulted in 100 model configurations. Models were developed using extreme gradient boosting in regression mode. XGBoost was used because it is well suited to multimodal tabular datasets, enabling the integration of demographic, clinical, and wearable-derived features while modelling complex relationships that may not be captured by linear methods. Hyperparameters were selected using a space-filling grid of 20 candidate combinations, with early stopping applied if performance did not improve after 50 rounds.

To reduce overfitting and minimise leakage from repeated observations within individuals, models were evaluated used grouped nested cross-validation (Supplementary table 3). The outer loop used 10-fold cross-validation grouped by participant and balanced for PHQ-8, ensuring that observations from the same participant did not appear in both the training and test sets. Within each outer training set, an inner 10-fold cross-validation loop was used to tune model hyperparameters. After tuning, the optimal hyperparameter combination was used to refit the model on the full outer training set, and performance was then evaluated in the corresponding held-out outer test fold.

Predictive performance was assessed using root mean square error (RMSE), mean absolute error (MAE), and the coefficient of determination ($R^2$). Performance metrics were calculated within each outer test fold and then summarised across folds. Model performance was compared across feature-set configurations to quantify the added predictive value of each group of predictors, with particular emphasis on the incremental contribution of wearable-derived features beyond baseline characteristics and recent PHQ-8 scores.

Calibration was assessed by regressing observed PHQ-8 scores on model-predicted scores using a linear calibration model. Calibration-in-the-large was quantified by the calibration intercept, with an ideal value of 0, and calibration slope was estimated, with an ideal value of 1. Ninety-five percent confidence intervals were calculated for both parameters. Calibration curves were visualised using locally estimated scatterplot smoothing (LOESS), with the identity line representing perfect calibration.

Feature contribution analyses were conducted to examine which variables most strongly influenced model predictions. Variable importance was quantified using xgb.importance(). Feature importance was summarised using gain, which measures the relative contribution of each predictor to improving model performance across all decision trees.

All analyses were conducted in R 4.4.3. Gradient boosting models were implemented using parsnip::boost_tree (v1.3.1) [20] with the xgboost engine (v1.7.9.1) [21]; in the tidymodels framework (v1.3.0) [22]. For further details on parameters used in data cleaning and model training, see the code available on Github at https://github.com/niamherrington/RADAR.

# Results

Of 623 participants enrolled in RADAR-MDD, 109 (17.2%) were excluded because missing Fitbit feature information meant that none of their fortnightly assessment windows remained eligible. A further 44 participants (6.9%) were excluded because no Fitbit data were returned, 13 (2.1%) because they returned fewer than two consecutive PHQ-8 questionnaires needed to define both the prior symptom score and subsequent outcome, and one participant was removed after failing quality control (no heart rate change registering on the device). The final analytical sample comprised 465 participants, contributing 7,362 fortnightly assessment windows.

Most participants were female (n=348; 74.8%), with a median age of 53.0 (IQR 26.0) at point of enrolment (Table 1). Approximately 50% (n=226) of participants had children, and a third were living with their partner (n=156, 33.5%). Chi-square tests of homogeneity were conducted to compare PHQ-8 response distributions before and after data cleaning (Supplementary Figure 1). After Benjamini–Hochberg correction for multiple testing, no significant differences were observed across the eight variables (all adjusted $p > .05$), and effect sizes were small (Cramér’s $V < 0.10$), indicating that data cleaning did not materially alter response distributions.

The median within-person range was 8 PHQ-8 points, and he median within-person SD in PHQ-8 was 2.6 points

Table 1: Baseline characteristics for analytical sample (n=465). PHQ-8: Patient health questionnaire-8

| **Variable** | **Summary** | **Missing, n (%)** |
| --- | --- | --- |
| Age at enrolment (years) | 53.0 [26.0] | 0 (0.0) |
| BMI ($kg/m^2$) | 26.2 [7.67] | 32 (6.8) |
| Baseline PHQ-8 score | 10.0 [9.0] | 0 (0.0) |
| Gender, n (%) | Female: 348 (74.8%)<br>Male: 117 (25.2%) | 0 (0.0) |
| Do you have children? n (%) | Yes: 226 (48.6%)<br>No: 238 (51.2%) | 1 (0.2) |
| Perceived social support, n (%) | Yes: 446 (95.9%)<br>No: 19 (4.1%) | 0 (0.0) |
| Educational qualifications, n (%) | Yes: 351 (75.5%)<br>No: 10 (2.1%) | 104 (22.3) |
| Cohabiting with partner, n(%) | Yes: 156 (33.5%)<br>No: 205 (44.1%) | 104 (22.3) |

XGBoost models were developed to predict fortnightly PHQ-8 scores across the 100 pre-specified model configurations. Overall, predictive performance was similar across the five aggregation methods, and the main findings were consistent regardless of whether Fitbit features were summarised using the median, median plus variance, linear slope, linear slope plus variance, or autocorrelation. For clarity, the main text presents results for models using linear slope aggregation, with results for the remaining aggregation methods reported in Supplementary Table 4.

Across Fitbit data configurations, models using baseline demographic and clinical information alone showed limited predictive performance and poorer calibration, with RMSE = 8.45, $R^2$ = 0.089, calibration slope = 0.18, and calibration intercept = 7.94. Adding Fitbit-derived features to these baseline models produced little improvement, with RMSE = 7.60, $R^2$ = 0.089, calibration slope = 0.28, and calibration intercept = 7.03 for the model using all passive Fitbit data. In contrast, models including the most recent PHQ-8 score performed substantially better, with RMSE =5.63, $R^2$ =0.28, calibration slope = 0.64, and calibration intercept = 3.58. Adding Fitbit-derived features to models that already included the most recent PHQ-8 score produced little additional improvement (RMSE = 4.69, $R^2$ = 0.48, calibration slope = 0.73, calibration intercept = 2.59), suggesting limited incremental value for predicting fortnightly PHQ-8 symptom severity (Figure 1, Supplementary Tables 4 and 5.

Calibration curves showed the same pattern (Supplementary Figure 2). Models without recent PHQ-8 scores were poorly calibrated, with predictions compressed towards the middle of the PHQ-8 distribution and substantial disagreement between predicted and observed scores. In contrast, models including recent PHQ-8 scores showed much closer agreement with observed symptom severity across the prediction range.

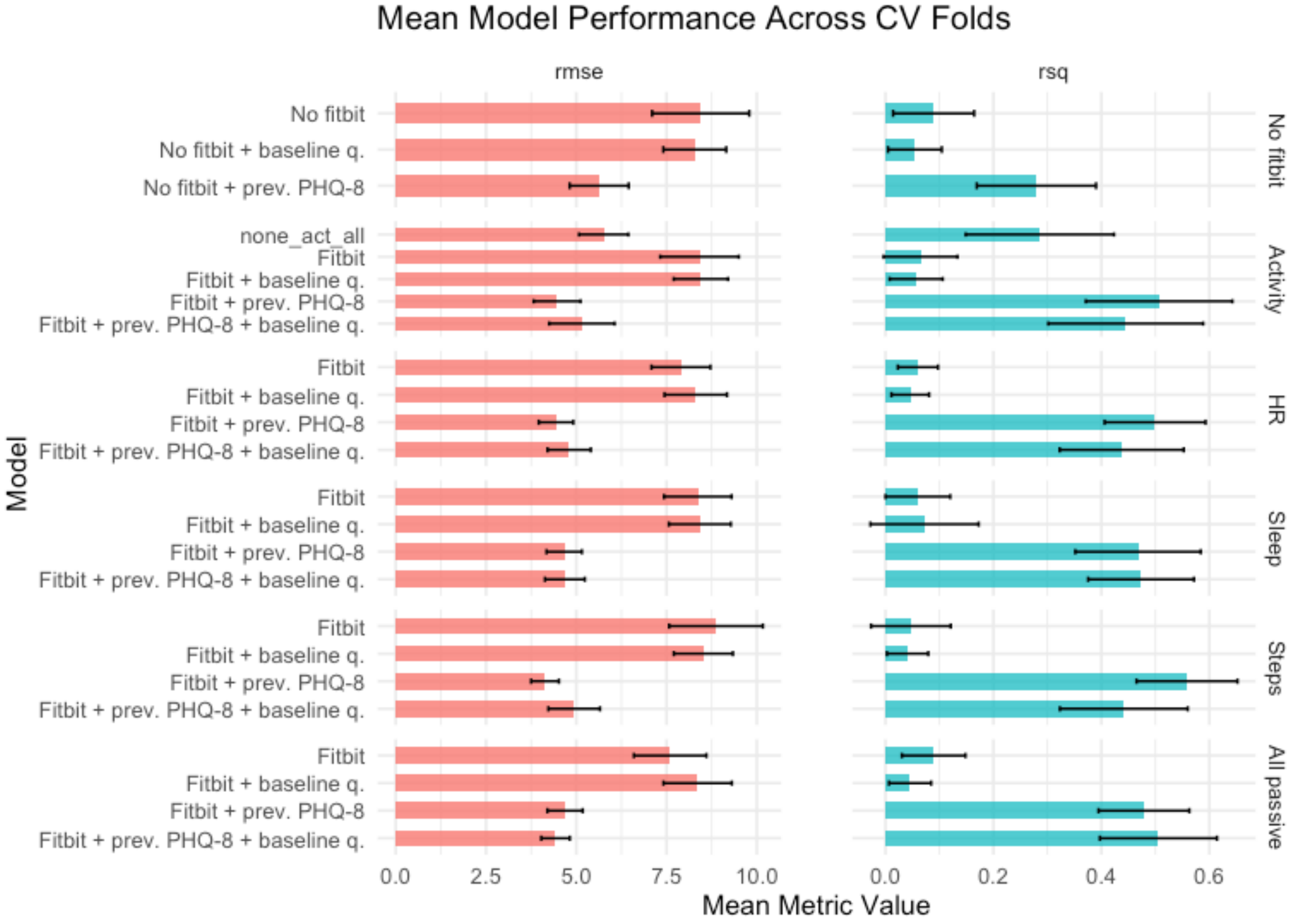

*Figure 1: Predictive performance of XGBoost models across feature set configurations. Bars represent average model performance across CV folds for a given model and metric. Error bars represent standard deviation across folds. HR: Heart rate. RMSE: Root mean square error. PHQ-8: Patient health questionnaire-8*

## Feature importance

When included, the most recent PHQ-8 score consistently emerged as the most influential predictor of subsequent depressive symptom severity (Figure 2), substantially outweighing the influence of passive behavioural features derived from wearable data. Among the RMT features, heart rate- and activity-derived variables contributed modestly in some models, whereas sleep and step-derived features were generally less influential. However, the relative contribution of all wearable-derived features was small compared with recent PHQ-8 scores.

This pattern suggests that while wearable-derived behavioural signals may capture aspects of participants’ daily functioning, their predictive value for short-term depressive symptom severity is limited when used in isolation. Instead, these features appear to provide complementary contextual information that may enhance predictions when combined with recent clinical symptom data. Overall, the feature contribution results reinforce the finding that self-reported symptom history remains the most informative predictor of near-term depression severity within this dataset.

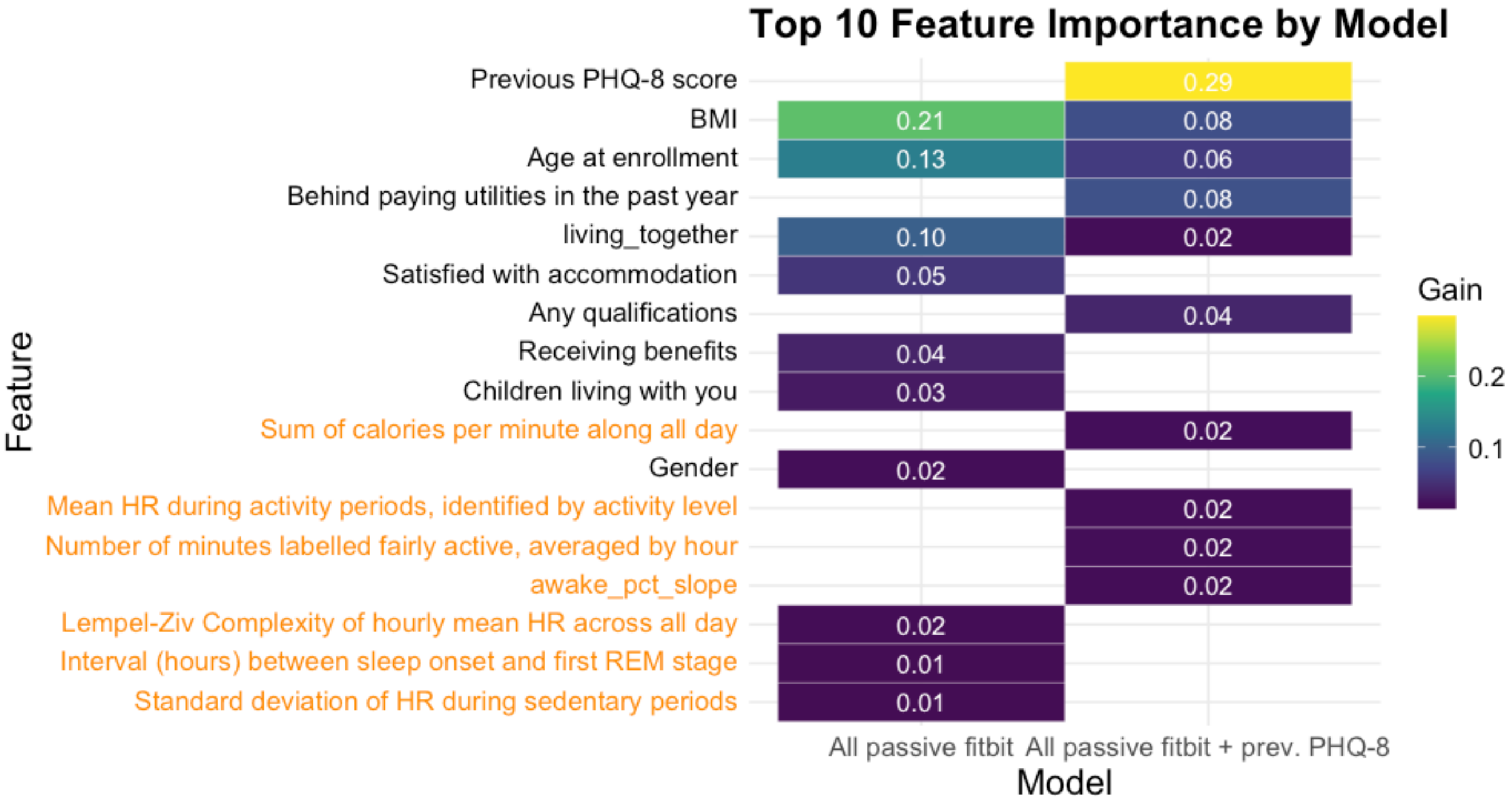

*Figure 2: Feature importance. Heatmap of gain for top 10 feature in models built using all passive Fitbit variables. With and without PHQ-8. Fitbit measures in orange. SDNN (standard deviation of normal-to-normal RR intervals), RMSSD (root mean square of successive differences).*

## Discussion

This study aimed to develop and internally validate models to predict depressive symptoms using passive wearable features and participant-reported questionnaire data. Predictive performance was driven primarily by the most recent PHQ-8 score, with passive wearable features adding limited incremental value. Models relying solely on passive wearable features without recent symptom scores showed poor predictive performance and calibration in this dataset, suggesting that these behavioural signals alone may not be sufficient for accurate short-term prediction of depressive symptom severity using this modelling approach.

Previous digital phenotyping studies have reported moderate predictive performance for depressive symptoms, although comparisons are limited by substantial heterogeneity in study design, outcome definitions, and evaluation metrics. A large-scale study combining wearable and contextual data reported $R2=0.41$ for PHQ-8 prediction, with lower performance observed when models were restricted to passive data alone ($R2 = 0.15$) [23].

Similarly, systematic reviews indicate that although some studies report high classification accuracy or AUC (often >0.90), these typically relate to binary detection of depression status rather than continuous symptom severity, and frequently involve small samples or risk of overfitting. For regression-based outcomes more comparable to our study, pooled RMSE values around 3.8–4.6 have been reported [24]. However, in the better performing models, other variables were included in the models, such as call information, and location [25].

These findings have implications for the clinical translation of RMT in depression. There is strong policy interest in expanding the use of digital health tools, such as the vision outlined by the UK Department of Health and Social Care that remote monitoring could become a routine component of care by 2035, with similar ambitions evident elsewhere in Europe; the Netherlands’ national health information strategy promotes digital and hybrid care models, while Spain’s Digital Health Strategy prioritises digitally enabled, data-driven healthcare services. However, our results suggest that the predictive capability of Fitbit-derived wearable data alone for depression may be limited. In our analyses, models that relied solely on passively collected wearable signals demonstrated poor discrimination and calibration, indicating that these data alone may not yet be sufficient for reliable prediction of symptom worsening or relapse. This finding should not be interpreted as evidence against passive RMT more broadly, as other studies have reported improved performance when combining wearable data with additional passive smartphone-derived signals such as mobility and communication patterns.

Passive sensing is often proposed as a complementary source of behavioural context alongside validated clinical assessments [26]. However, our findings provide limited support for this interpretation in the present analysis. Although models including recent PHQ-8 scores performed substantially better than models without prior symptom information, adding wearable-derived features to models that already included recent PHQ-8 scores produced little additional improvement. This suggests that, at least in this dataset and over a fortnightly prediction horizon, passively collected wearable features did not meaningfully improve prediction beyond recent self-reported symptoms. Further work is needed to determine whether RMT-derived features have greater value with alternative feature engineering approaches, longer prediction horizons, more personalised modelling strategies, or outcomes such as clinically significant deterioration or relapse.

One possible explanation for the limited predictive performance observed is the way outcomes and wearable-derived features were defined. Depressive symptoms were measured using fortnightly PHQ-8 assessments, which may represent a relatively long interval compared with the temporal dynamics captured by wearable devices [27]. Behavioural signals such as sleep, activity, and circadian rhythms can fluctuate substantially at daily or even intra-daily timescales. Aggregating wearable data into 14-day summaries may therefore obscure meaningful short-term patterns relevant to symptom worsening, particularly if these changes occur only in the days immediately before a PHQ-8 assessment. In addition, the feature engineering strategy used in this study relied on relatively simple summary measures, including median, variance, slope, and autocorrelation within predefined windows. These features may not capture more complex temporal patterns, such as changes in regularity, fragmentation, day-to-day instability, or deviations from an individual’s usual behaviour [28]. As a result, the limited performance of wearable-derived features in this analysis may reflect, at least in part, a mismatch between the temporal resolution of the passive data, the timing of the symptom outcome, and the feature summaries used for prediction.

This also reflects a broader conceptual distinction between objective behavioural measurement and subjective symptom experience. Passive sensing captures what people do, whereas the PHQ-8 captures how people feel. While these domains are related, they are not interchangeable, and discrepancies between objective behaviour and subjective symptom reporting are well recognised in depression. Consequently, imperfect correspondence between wearable-derived features and PHQ-8 scores should be expected, and may partially explain the modest predictive performance observed.

Emerging approaches based on deep learning and representation learning offer a potential alternative. For example, recent work using sequence-based autoencoder models on wearable data has demonstrated the ability to learn latent representations of daily behavioural trajectories and identify temporally salient patterns associated with depression outcomes. These approaches may better capture short-term fluctuations and intermediate trends (e.g. weekly dynamics), suggesting that models operating at finer temporal resolution—rather than aggregated multi-week summaries—may improve predictive performance. However, although more sophisticated temporal modelling approaches may extract additional information from wearable data, the absence of a strong signal from the Fitbit-derived features in the current analysis suggests that gains from increasingly complex modelling may be limited unless more informative behavioural or physiological markers are available.

Although XGBoost demonstrated reasonable performance and offered several practical advantages for structured tabular data, alternative modelling approaches may better capture the complex temporal characteristics of mental health data. In particular, methods designed to learn latent representations of behavioural trajectories may provide a richer understanding of fluctuations and non-linear patterns. One promising direction for future research is the use of autoencoders or related deep learning architectures. Autoencoders are capable of learning compressed representations of high-dimensional temporal data, potentially enabling the identification of subtle behavioural signatures associated with mental health outcomes. Unlike manually engineered aggregate features, these approaches may preserve meaningful temporal variation while reducing noise and redundancy.

Another important consideration is the extent to which population-level models can adequately capture individual differences in mental health trajectories. Although models such as XGBoost are effective at identifying generalisable patterns across cohorts, mental health experiences are often highly personalised, with substantial heterogeneity in behavioural responses, symptom progression, and contextual influences between individuals. Future work could explore the use of N-of-1 or individual-level modelling approaches, in which models are trained and evaluated separately for each participant. Future studies could decompose predictors into between-person (person-level averages) and within-person (deviations from an individual's usual level) components, allowing models to distinguish stable individual differences from dynamic changes that may be more informative for predicting symptom trajectories. Such approaches may be particularly valuable when using high-frequency longitudinal data, as they allow the identification of personalised behavioural signatures associated with changes in mental health status. For example, fluctuations in sleep, activity, social interaction, or routine may have different predictive importance across individuals.

This distinction may be particularly important when predicting self-reported symptom change. Previous work has shown that apparently strong performance in digital phenotyping can arise from capturing stable between-person differences rather than meaningful within-person variation, emphasising the importance of evaluating models against individual-level baselines [29]. More recent work has also highlighted the potential for regression to the mean to inflate apparent predictive performance when modelling symptom change [30]. Future analyses could therefore explicitly separate within- and between-person effects and evaluate whether wearable-derived features improve prediction beyond an individual's recent or typical PHQ-8 level.

A particular strength to this study was the implementation of a rigorous internal validation strategy. Specifically, the use of nested cross-validation with grouping by participant reduces the risk of information leakage arising from repeated measurements within individuals and provides a more robust estimate of out-of-sample predictive performance. By separating model tuning from evaluation, this approach helps to minimise optimism bias and enhances the reliability of the reported performance metrics.

We conducted a systematic comparison of multiple modelling configurations, including different combinations of Fitbit-derived data streams (e.g. activity, heart rate, sleep), feature sets, and aggregation strategies. This comprehensive analytical framework allows for a more transparent assessment of the incremental value of passive wearable features beyond established predictors, such as recent PHQ-8 scores. By explicitly evaluating models with and without prior symptom information, the study provides clear evidence regarding the relative contribution of passive sensing data.

Additionally, the analysis reflects a realistic applied setting by using routinely collected wearable data and questionnaire responses, rather than highly curated or experimental datasets. As such, the findings may be more representative of the challenges encountered when implementing remote monitoring technologies in real-world clinical contexts.

Several limitations should be considered when interpreting these findings. Firstly, not all participants were able to complete the PHQ-8 every two weeks throughout the study period, resulting in incomplete outcome data. This may introduce selection bias, as analyses are restricted to individuals who consistently responded to questionnaires and continued wearing their Fitbit devices. As a result, the sample may overrepresent participants who are more engaged with the study and remote monitoring technologies, potentially limiting generalisability to broader clinical populations.

Secondly, missing data from both self-report and wearable streams required the use of defined observation windows. Although missing data is fundamental to this type of study, the choice of window length may influence the stability and interpretability of derived features [31]. Third, the behavioural features used in the models were derived from aggregated wearable signals, and alternative feature engineering approaches or higher-resolution temporal modelling may yield different results. Fourthly, the sample size limited our ability to model more clinically meaningful outcomes such as depressive relapse, and the analysis therefore focused on change in PHQ-8 score rather than relapse events. Larger datasets with longer follow-up will be important to evaluate whether remote monitoring technologies can reliably predict clinically significant changes in depression.

Finally, the choice to aggregate wearable features over fixed windows aligned with fortnightly PHQ-8 assessments may not fully reflect the temporal dynamics of depressive symptom change. Behavioural signals captured by wearable devices can vary at much shorter timescales, and aggregation over 14-day periods may obscure short-term fluctuations that are more proximally related to symptom worsening.

In conclusion, predicting depression and symptom worsening using passive behavioural data remains inherently challenging. Depression is a heterogeneous condition influenced by biological, psychological, and social factors that may not be fully reflected in passive digital signals. Wearable devices primarily capture behavioural proxies such as activity and sleep, which may only indirectly relate to underlying mood states. Consequently, while remote monitoring technologies provide valuable contextual information about daily behaviour, their predictive capacity may be limited when used in isolation. In this study, passive wearable features added little to recent self-reported symptom scores, suggesting that further methodological development and validation are needed before passive sensing can be used to support routine prediction of depression severity or symptom worsening.

## Funding

This study represents independent research funded by the National Institute for Health Research (NIHR) Biomedical Research Centre at South London and Maudsley NHS Foundation Trust and King's College London. The views expressed are those of the authors and not necessarily those of the NHS, the NIHR or the Department of Health. FL is financially supported by the Dutch Research Council and the Dutch Ministry of Education, Culture and Science (NWO gravitation grant number [024.005.010]), for the research project “Stress in Action” (www.stress-in-action.nl). This work was also funded by the Spanish Ministry of Science and Innovation [grant number TED2021-131106 B-I00], by the European Social Fund (EU), and by the Aragon Government (Spain) through BSICoS group [grant number T39_23R].

## Acknowledgments

We thank all the members of the RADAR-CNS patient advisory board for their contribution to the device selection procedures, and their invaluable advice throughout the study protocol design. We also acknowledge NIHR BRC, King's College London, South London and Maudsley NHS Trust and King’s Health Partners. This paper reports research which was part-funded by the National Institute for Health and Care Research (NIHR) Biomedical Research Centre (BRC): Maudsley. The views expressed are those of the author(s) and not necessarily those of the NIHR or the Department of Health and Social Care.

## Conflicts of Interest

MH is the principal investigator of the RADAR-CNS program, a precompetitive public-private partnership funded by the Innovative Medicines Initiative and the European Federation of Pharmaceutical Industries and Associations. The program received support from Janssen, Biogen, MSD, UCB, and Lundbeck. SV and VAN were full-time employees of Janssen Research & Development LLC and held company stocks/stock options at the time of study conduct. RJBD is the director for cogstack, Onsentia and have advisory roles for Megi.ai and JJ. AAF has shares in Alphabet, the parent company of FitBit. The other authors declare no conflicts of interest.

## Data availability

The data that support the findings of this study are available from the Remote Assessment of Disease and Relapse in Major Depressive Disorder (RADAR-MDD) study, but restrictions apply to the availability of these data, which were used under license for this study, and so are not publicly available. Data are, however, available from the authors upon reasonable request and with permission of the RADAR-MDD.

## Author contributions

NE: Conceptualization, Methodology, Formal Analysis, Writing – Original Draft; FM, SS and FL: Data Curation, Project Administration, Writing – Review; CO: Data Curation, Writing – Review; DL: Data Curation, Project Administration, Writing – Review; YZ: Software, Writing – Review; AF: Data Curation, Software, Project Administration; JMH: Project Administration, Funding Acquisition, Writing – Review; BP: Project administration, Funding Acquisition, Writing – Review; TW, RB, VN: Project Administration, Funding Acquisition; MH: Conceptualization, Methodology, Project Administration, Supervision, Funding Acquisition, Writing – Review; SV, NC: Conceptualization, Methodology, Data Curation,

Project Administration, Supervision, Writing – Original Draft; EC: Conceptualization, Methodology, Validation, Supervision, Writing – Original Draft

# Abbreviations

MDD: Major depressive disorder

NHS: National Health Service

PHQ: Patient Health Questionnaire

RADAR: Remote Assessment of Disease and Relapse

RMSE: Root Mean Square Error

RMT: Remote measurement technologies

UK: United Kingdom

# Supplementary Materials

## Data Cleaning

1. Remove participants with no fitbit data (N = 588)
2. Remove subjects failing QC (N = 587)
3. Remove subjects with < 2 PHQ-8 entries (N = 574)
4. Remove PHQ-8 entries < 11 days after previous report, or > 17 days after
5. Remove out-of-scope variables
6. Winsorising variables (Set an upper and lower threshold for the variable, then reduce all outliers above the upper threshold to this value, and increase all values below the lower)
7. Remove entries with > 50% missing across a 14-day window for RMT
8. Aggregate over a 14-day window
9. Remove variables with > 50% missing data
10. Remove subjects with < 2 PHQ-8 entries (N = 465)
11. Convert logical columns to numeric (TRUE =1, FALSE = 0)

Questionnaire data was checked for consistency of input data, out of scope responses, and missingness.

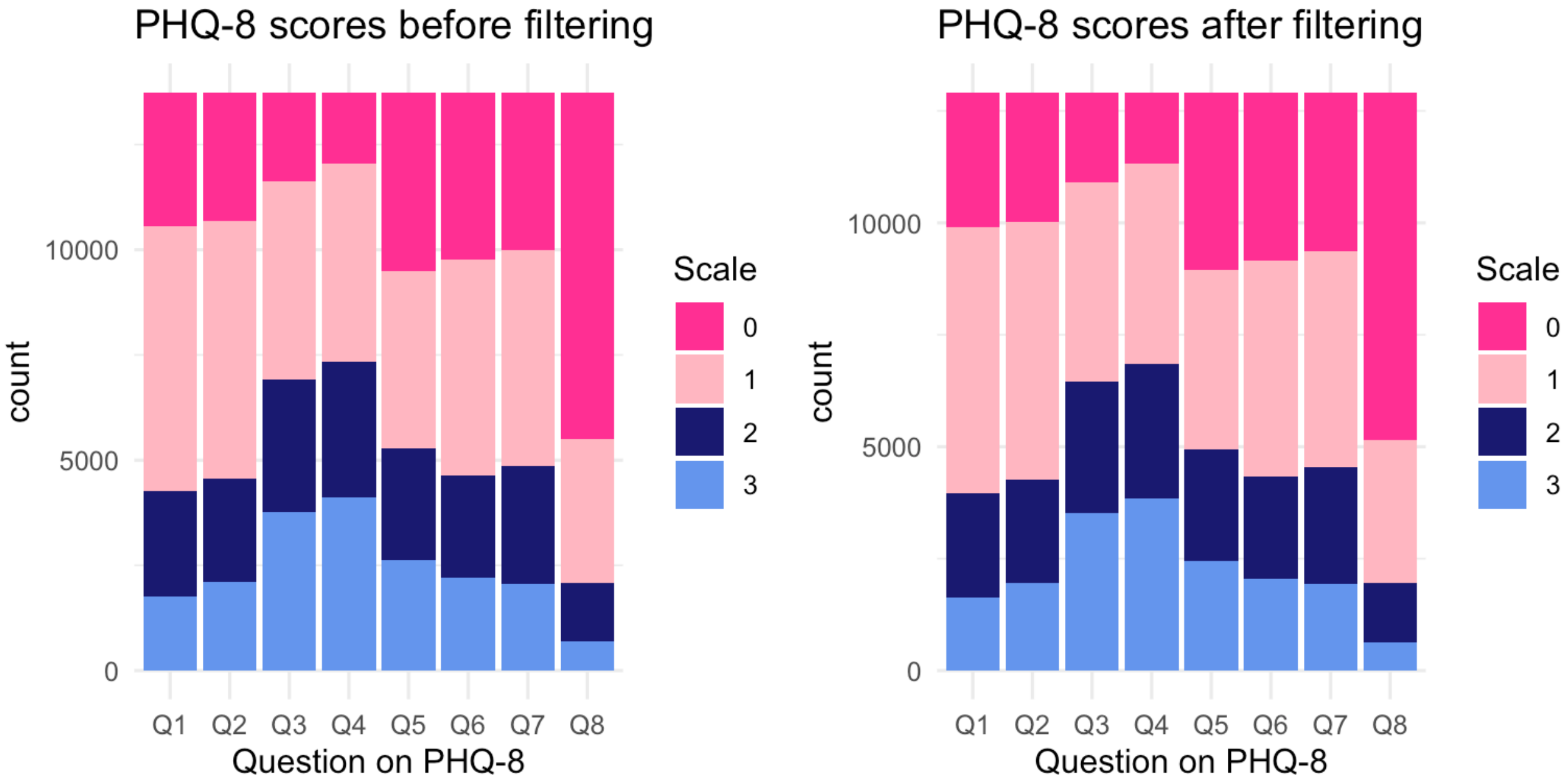

Supplementary Figure 1: Distribution of answers to PHQ-8 questions before and after filtering

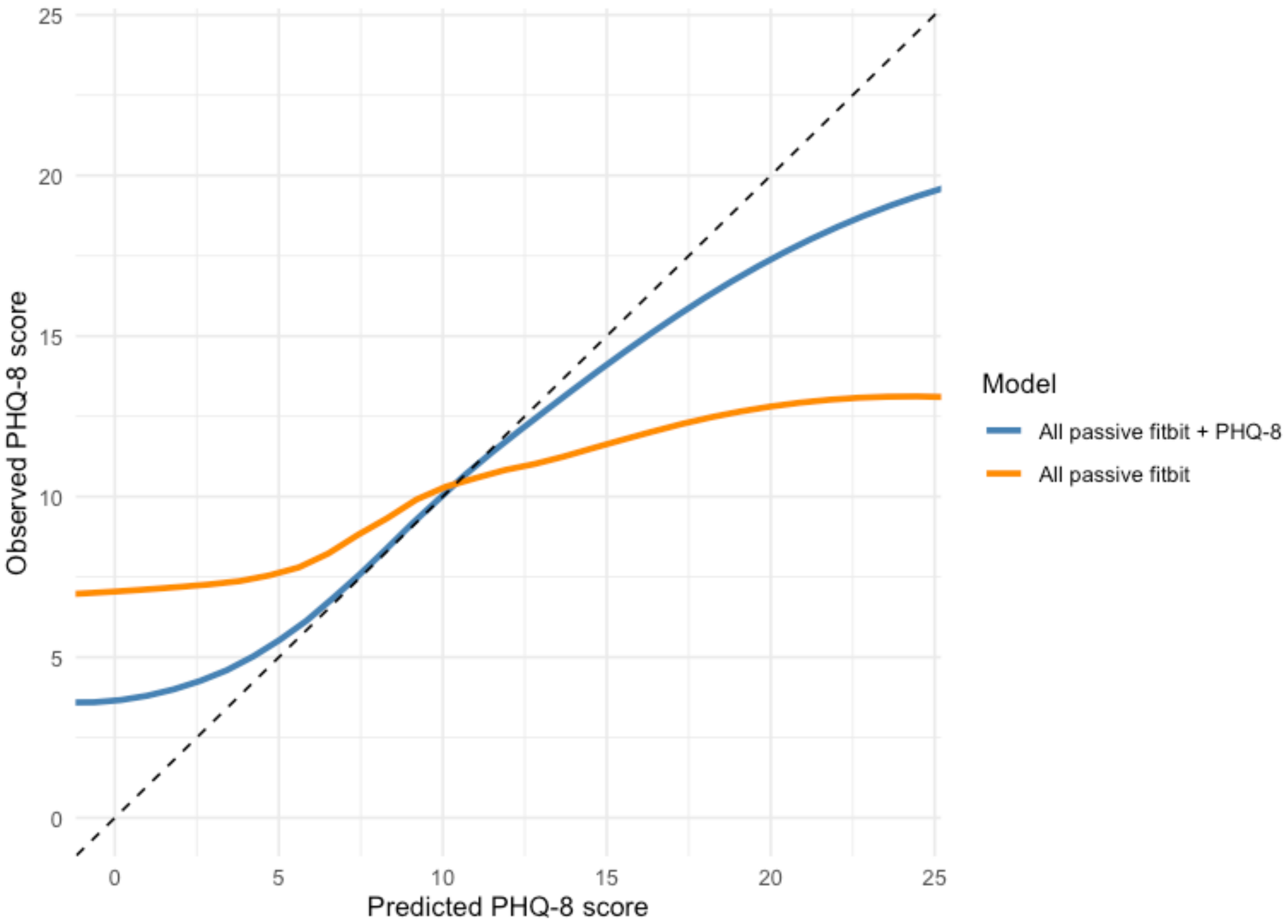

Supplementary Figure 2: Calibration curves for two models using all passive fitbit, with and without PHQ-8

Supplementary Table 1: Description of feature list used for training models. (Large, separate excel file)

Supplementary Table 2: Hyperparameters for each xgboost trained model

Supplementary Table 3: Distribution of PHQ-8 score across outer cross validation folds

| Fold | Train (n) | Test (n) | Train PHQ-8 Mean ± SD | Test PHQ-8 Mean ± SD |
| --- | --- | --- | --- | --- |
| 1 | 6637 | 725 | 9.7 ± 6.1 | 10.9 ± 6.1 |
| 2 | 6500 | 862 | 9.9 ± 6.2 | 9.2 ± 5.4 |
| 3 | 6605 | 757 | 9.9 ± 6.2 | 9.3 ± 5.9 |
| 4 | 6550 | 812 | 9.8 ± 6.2 | 9.5 ± 5.5 |
| 5 | 6649 | 713 | 9.8 ± 6.2 | 9.9 ± 5.7 |
| 6 | 6692 | 670 | 9.7 ± 6.1 | 10.7 ± 6.0 |
| 7 | 6727 | 635 | 9.7 ± 6.1 | 10.6 ± 6.8 |
| 8 | 6664 | 698 | 9.8 ± 6.2 | 9.7 ± 5.7 |
| 9 | 6615 | 747 | 9.9 ± 6.1 | 9.3 ± 6.7 |
| 10 | 6619 | 743 | 9.8 ± 6.0 | 9.3 ± 7.2 |

Supplementary table 4: Model performance across cross validated folds for different data partitions and aggregations. (Large, separate excel file)

Supplementary table 5: Calibration curve intercept and slope values for different data partition and aggregations. (Large, separate excel file).

# References

1. Bains, N. and S. Abdijadid, *Major depressive disorder*. 2025: StatPearls Publishing, Treasure Island.
2. Atagün Mİ, A.-O., *Longitudinal trajectories of major depressive disorder provide further clinical perspectives for precision psychiatry.* (2769-2558 (Electronic)).
3. Kosiyaporn, H., et al., *Association between sleep and physical activity data, and depressive symptoms in Thai elderly.* PLoS One, 2025. **20**(8): p. e0329978.
4. Spathis, D., et al., *Passive mobile sensing and psychological traits for large scale mood prediction*, in *Proceedings of the 13th EAI International Conference on Pervasive Computing Technologies for Healthcare*. 2019, ACM.
5. De Angel, V., et al., *Digital health tools for the passive monitoring of depression: a systematic review of methods.* NPJ Digit. Med., 2022. **5**(1): p. 3.
6. Sheikh, M., M. Qassem, and P.A. Kyriacou, *Wearable, environmental, and smartphone-based passive sensing for mental health monitoring.* Front. Digit. Health, 2021. **3**: p. 662811.
7. Shen, S., et al., *Passive sensing for mental health monitoring using machine learning with wearables and smartphones: Scoping review.* J. Med. Internet Res., 2025. **27**: p. e77066.
8. Amin, R., et al., *Use of mobile sensing data for longitudinal monitoring and prediction of depression severity: Systematic review.* J. Med. Internet Res., 2025. **27**: p. e57418.
9. Saeb, S., et al., *Mobile phone sensor correlates of depressive symptom severity in daily-life behavior: An exploratory study.* J. Med. Internet Res., 2015. **17**(7): p. e175.
10. Canzian, L. and M. Musolesi, *Trajectories of depression*, in *Proceedings of the 2015 ACM International Joint Conference on Pervasive and Ubiquitous Computing*. 2015, ACM.
11. Pagès, E.A.-O.X., et al., *Contribution of physiological dynamics in predicting major depressive disorder severity.* (1469-8986 (Electronic)).
12. Matcham, F., et al., *Remote assessment of disease and relapse in major depressive disorder (RADAR-MDD): a multi-centre prospective cohort study protocol.* BMC Psychiatry, 2019. **19**(1): p. 72.
13. Matcham, F., et al., *Remote Assessment of Disease and Relapse in Major Depressive Disorder (RADAR-MDD): recruitment, retention, and data availability in a longitudinal remote measurement study.* BMC Psychiatry, 2022. **22**(1): p. 136.

14. Kroenke, K., et al., *The PHQ-8 as a measure of current depression in the general population.* J. Affect. Disord., 2009. **114**(1-3): p. 163–173.

15. Matcham, F., et al., *The relationship between wearable-derived sleep features and relapse in Major Depressive Disorder.* Journal of Affective Disorders, 2024. **363**: p. 90–98.

16. Zhang, Y., et al., *Longitudinal Assessment of Seasonal Impacts and Depression Associations on Circadian Rhythm Using Multimodal Wearable Sensing: Retrospective Analysis.* J Med Internet Res, 2024. **26**: p. e55302.

17. Ranjan, Y., et al., *RADAR-Base: Open source mobile health platform for collecting, monitoring, and analyzing data using sensors, wearables, and mobile devices.* JMIR MHealth UHealth, 2019. **7**(8): p. e11734.

18. Simblett, S., et al., *Barriers to and Facilitators of Engagement With mHealth Technology for Remote Measurement and Management of Depression: Qualitative Analysis.* JMIR Mhealth Uhealth, 2019. **7**(1): p. e11325.

19. Wu, Y., et al., *Equivalency of the diagnostic accuracy of the PHQ-8 and PHQ-9: a systematic review and individual participant data meta-analysis.* 2019(1469-8978 (Electronic)).

20. Kuhn, M. and D. Vaughan, *parsnip: A Common API to Modeling and Analysis Functions.* 2026.

21. Chen, T., et al., *xgboost: Extreme Gradient Boosting.* 2026.

22. Kuhn, M. and H. Wickham, *Tidymodels: a collection of packages for modeling and machine learning using tidyverse principles.* 2020.

23. Zhang, Y., et al., *Large-scale digital phenotyping: Identifying depression and anxiety indicators in a general UK population with over 10,000 participants.* J. Affect. Disord., 2025. **375**: p. 412–422.

24. Abd-Alrazaq, A., et al., *Systematic review and meta-analysis of performance of wearable artificial intelligence in detecting and predicting depression.* NPJ Digit. Med., 2023. **6**(1): p. 84.

25. Mullick, T., et al., *Predicting depression in adolescents using mobile and wearable sensors: Multimodal machine learning-based exploratory study.* JMIR Form. Res., 2022. **6**(6): p. e35807.

26. Fulford, D. and N.C. Jacobson, *Passive sensing of behavioral markers of psychopathology: Introduction to the special issue.* J. Psychopathol. Clin. Sci., 2025. **134**(8): p. 855–859.

27. Price, G.D., et al., *Using digital phenotyping to capture depression symptom variability: detecting naturalistic variability in depression symptoms across one year using passively collected wearable movement and sleep data.* Transl. Psychiatry, 2023. **13**(1): p. 381.

28. Alam, N.B., et al., *Challenges and standardisation strategies for sensor-based data collection for digital phenotyping.* Commun. Med. (Lond.), 2025. **5**(1): p. 360.

29. DeMasi, O., K. Kording, and B. Recht, *Meaningless comparisons lead to false optimism in medical machine learning.* PLOS ONE, 2017. **12**(9): p. e0184604.

30. Radua, J., et al., *Regression to the mean inflates accuracy in machine learning prediction of symptom change.* Nature Mental Health, 2026.

31. Sun, S., et al., *Challenges in using mHealth data from smartphones and wearable devices to predict depression symptom severity: Retrospective analysis.* J. Med. Internet Res., 2023. **25**: p. e45233.